\documentclass[twoside,11pt]{article}

\usepackage[preprint]{jmlr2e}
\usepackage{booktabs}
\usepackage{amsmath}

\def\ARXIVVERSION{}

\newif\ifarxiv
\ifdefined\ARXIVVERSION \arxivtrue \else \arxivfalse \fi

\usepackage{lastpage}
\jmlrheading{--}{2026}{--}{8/15/26}{--}{--}{Emmilly Immaculate Namuganga and Mike Mwanje}
\makeatletter
\def\ps@jmlrtps{\let\@mkboth\@gobbletwo%
\def\@oddhead{}%
\def\@oddfoot{\parbox[t]{\textwidth}{\raggedright \scriptsize
Proceedings of 2026 AI for African Languages Conference. PMLR 2026.\\[5pt]
\copyright 2026 Emmilly Immaculate Namuganga and Mike Mwanje.\\[5pt]
License: CC-BY 4.0, see \url{https://creativecommons.org/licenses/by/4.0/}.\hfill}}%
\def\@evenhead{}\def\@evenfoot{}}
\makeatother

\ShortHeadings{How Widespread Is Accent-Language Confusion Across African Accents?}{Emmilly Immaculate Namuganga and Mike Mwanje}
\firstpageno{1}

\begin{document}

\title{How Widespread Is Accent-Language Confusion in MMS-LID? A Broad
Sweep Across African Accents in AfriSpeech-200}

\author{ \\
    \name Emmilly Immaculate Namuganga \email enamugan@andrew.cmu.edu \\
    \name Mike Mwanje \email mmwanje@alumni.cmu.edu \\
    \addr Carnegie Mellon University Africa \\
    College of Engineering \\
    Carnegie Mellon University
}

\editor{}

\maketitle

\begin{abstract}%   <- trailing '%' for backward compatibility of .sty file
Language identification (LID) models often label accented speech as the
speaker's native language instead of the language spoken. We measure how
common this is for \texttt{facebook/\allowbreak mms-lid-4017} on every clip of 39
accents of English in AfriSpeech-200 (54{,}550 clips, 2{,}004 speakers),
averaging each rate over an accent's speakers and then over accents.
Choosing freely among its 4{,}017 languages, the model fails to recognize
English in more than half the clips for 18 of 39 accents, yet labels
English as the speaker's native language for only 4.1\% of clips in the
average accent, and most errors go to a few regional hub languages
(Nigerian Pidgin, Shona, Swahili) and to Occitan. Forced to choose between English and the native
language, a probe of its preference, the model picks the native language for 14.5\% of clips in the average accent and for more than a
quarter of clips in 9 of 39 accents (Pidgin 69\%, Yoruba 66\%). Three controls qualify this. The own language beats
English more often than other accents' languages do for 13 accents, but non-African
codes, led by Occitan, beat English even more often, Nigerian English without
an L1 label shows a similar pull, and on native-English speech the same
codes beat English for only 3\%. Pidgin speakers read standard English
prompts, so their result reflects accent, not creole. A second model,
ECAPA-TDNN, misses English even more often and is pulled toward Swahili.
The difficulty is broad, but largely regional rather than tied to each
speaker's native language.
\end{abstract}


\section{Introduction}
\label{sec:intro}

LID is usually the first step in speech systems for low-resource
languages, deciding what happens next. Getting it right matters most
where language technology research has lagged behind
\citep{orife2020masakhane}. Meta's Massively Multilingual Speech
project \citep{pratap2024mms} makes broad LID possible by adding a
linear classifier to a pretrained wav2vec~2.0 model
\citep{baevski2020wav2vec2,babu2022xlsr} and fine-tuning the whole
model, covering up to 4{,}017 languages. \citet{bafna2025accent}
showed a problem in this setting, calling it
\emph{accent-language confusion}. LID models often wrongly label
accented speech as the speaker's native (first) language instead of the
language actually spoken, across several models, including a
fine-tuned MMS model. Their error analysis on EdAcc \citep{sanabria2023edacc} already includes a
few speakers of African Englishes, with Yoruba among the most frequent wrong labels for
Nigerian English and Swahili among those for Kenyan English, but these
accents have only a
handful of speakers each and are not discussed.

Does this happen only occasionally, or does it show up broadly whenever
a large multilingual LID model hears accented speech in a language it
also knows? We measure it across 39 African accents in AfriSpeech-200
\citep{olatunji2023afrispeech}, using every clip and averaging rates
over speakers. We test both the
model's free decoding and a narrower probe of its preference between
English and the native language, and we add controls that separate a
pull toward each speaker's own language from English simply scoring low.
We find that when the model mislabels English it rarely picks the
speaker's own language, as for 38 of 39 accents most wrong labels are
other languages, often a few regional hub languages, a pattern a second
model shares.

\section{Related Work}
\label{sec:related}

Automatic systems have long been able to classify foreign accents of
English \citep{hansen1995foreign} and to recognize a speaker's first
language from their accented English \citep{schuller2016interspeech}, and non-native speech
is known to raise LID error rates, from 19\% to 31\% for Dutch speakers
in an early phonotactic system \citep{wanneroy1999acoustic} and more so
the stronger the accent in a neural one \citep{kukk2022improving}. Accent
also hurts speech recognition \citep{sanabria2023edacc}.
\citet{bafna2025accent} showed that these LID errors often go toward the
speaker's native language, and they explain this by how LID models
process sound. They find that
reversing the order of short chunks of audio barely changes ECAPA-TDNN
or MMS, which suggests that both rely heavily on short, accent-related
sound patterns. Their comparison models include an ECAPA-TDNN
model trained on VoxLingua107 and an MMS-based model, the same family as
ours but a different checkpoint. Concurrent work finds the same confusion in all five MMS-LID
models, including \texttt{mms-lid-4017}, for non-African accents of
English, with most errors going to the speaker's native language or a
related language, and reduces it by removing one first-language
direction from the model's representations \citep{kim2026mitigating}. Other work improves LID by adding
phonotactic modeling, which helps separate closely related languages
\citep{liu2022pholid}, or by training on speaker geolocation as a proxy
task \citep{foley2024geolocating}, and \citet{bafna2025accent} find
this geolocation-based model the most robust to L2 accents. MMS-LID itself is fine-tuned on FLEURS
\citep{conneau2023fleurs} and VoxLingua-107 \citep{valk2021voxlingua107}
together with Meta's own MMS recordings, which cover several thousand
more languages. Widely used benchmarks such as the 2020 release of
Common Voice \citep{ardila2020commonvoice} and NIST LRE 2017
\citep{sadjadi2018nist} cover almost none of the languages we test here
as native languages (essentially only Kinyarwanda and Portuguese). NIST LRE 2022 \citep{lee2023lre22} later focused on
African languages and includes four of ours (Afrikaans, Venda, Xhosa,
and Zulu).
For our sweep, we use AfriSpeech-200 \citep{olatunji2023afrispeech}, 200
hours of Pan-African accented English labeled by speaker accent across
120 accent categories from 13 countries, originally built for speech
recognition. An earlier use of accent-labeled African speech is \citet{owodunni2024accentfold}'s AccentFold, which uses learned
accent embeddings to choose training data for adapting speech
recognition to unseen accents. We ask
a related but different question, not how well speech recognition
handles these accents, but how often an LID model mistakes the accent
itself for the spoken language.

\section{Background}
\label{sec:background}

\texttt{facebook/mms-lid-4017} is a \texttt{Wav2Vec2ForSequenceClassification}
model. A wav2vec~2.0 encoder turns each audio clip into a sequence of
frame vectors, which are projected to 1{,}024 dimensions and averaged
into a single vector $h \in \mathbb{R}^{1024}$. One linear layer then
scores $h$ against $C=4{,}017$ languages,
$\text{score}_l(h) = w_l^\top h + b_l$, and picks the highest score as
the answer, $\hat l = \arg\max_l \text{score}_l(h)$. This is what the model
actually does when nothing limits its choices. But a real system almost
never needs to choose among all 4{,}017 languages, only the small
number it actually supports. We test two setups throughout this paper.
\textbf{Full} decoding lets the model choose freely as above.
\textbf{Restricted} decoding forces a choice between only \texttt{eng}
and the clip's expected native language $s$, the language code we assign
to its accent label (e.g.\ \texttt{yor} for Yoruba-accented English;
Section~\ref{sec:sweep}), by directly comparing
$\text{score}_{\texttt{eng}}(h)$ and $\text{score}_s(h)$ from the exact
same model output, so no new computation is needed.

\section{Data and Method}
\label{sec:sweep}

Every clip in AfriSpeech-200 is genuinely English speech, labeled with
the speaker's accent, so the correct answer is always \texttt{eng}, and
each accent has an expected native language it might get confused with
(for example, Yoruba-accented English is expected to pull toward
\texttt{yor}). We built a mapping by hand from accent names to
MMS-LID-4017 language codes, only where we were confident, leaving out
minority languages without a clear code and accents with more than one
possible native language (like ``Hausa/Fulani''), since those do not
have one single guess to test. We checked every code against the
model's real list of languages. This gives 39 African accents spanning
West, East, and Southern Africa\ifarxiv\ (the full mapping, with per-accent
results, is in Appendix~\ref{app:mapping})\else\ (Table~\ref{tab:codes})\fi, plus
AfriSpeech-200's \emph{English} accent label, which we keep only as a
control and leave out of every average, since its expected native
language is \texttt{eng} itself. We keep AfriSpeech-200's accent labels
as they are, although eight pairs name the same language (e.g.\ Swahili
and Kiswahili, Zulu and isiZulu), because their speakers do not overlap;
the 39 accents therefore cover 31 native-language codes, and merging each
pair changes the mean restricted rate only from 14.5\% to 15.3\%.
Four codes need a note. Swahili and Kiswahili use \texttt{swh}, the
model's Swahili label, Twi uses \texttt{aka} because Twi is a variety of
Akan, and Kanuri uses \texttt{knc} (Central Kanuri).

We use every clip of the train, dev, and test splits for these accents,
54{,}550 clips from 2{,}004 speakers, between 50 and 15{,}378 clips and
between 1 and 683 speakers per accent. No speaker appears in more than
one split. A few speakers record far more clips than others, so a rate
pooled over clips can be dominated by one person. We therefore report
\emph{speaker-balanced} rates. We first compute, for each speaker, the
share of their clips labeled with the native language, and then average
these shares over the accent's speakers, so that every speaker counts
once. Clips from the same speaker are not independent, so we get 95\%
confidence intervals by resampling speakers rather than clips (5{,}000
bootstrap draws).

\section{Results}
\label{sec:results}

\begin{figure}[t]
\centering
\includegraphics[width=\textwidth]{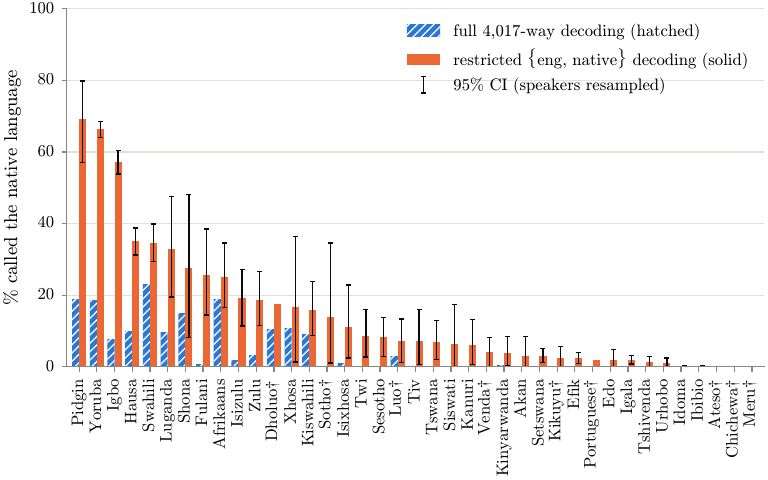}
\caption{How often the model labels English speech as the speaker's
native language, for each accent. Hatched blue bars show the model choosing among all
4{,}017 languages, and solid orange bars show it choosing only between
English and the native language. Each rate is the average over the
accent's speakers. Black lines show 95\% confidence intervals from
resampling speakers; accents with only one speaker have none.
$^\dagger$Fewer than five speakers.}
\label{fig:sweep}
\end{figure}

\begin{figure}[t]
\centering
\includegraphics[width=\textwidth]{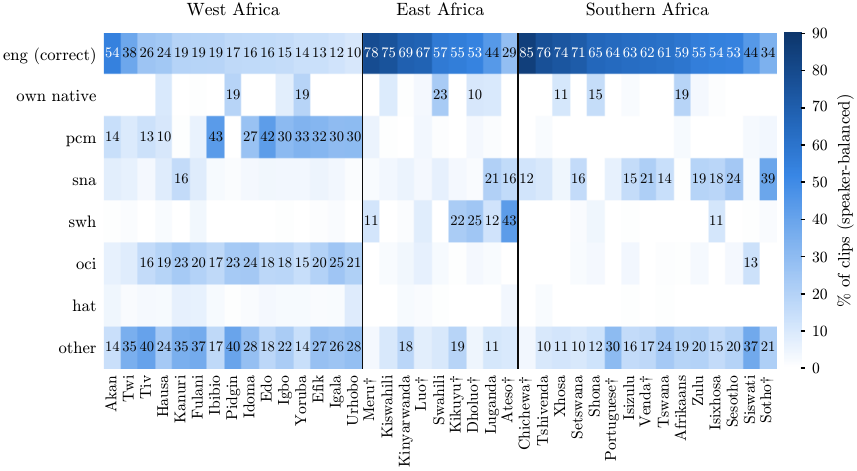}
\caption{Which label the model gives English clips when it chooses
among all 4{,}017 languages. Each column is one accent, grouped by
region, and each column adds up to 100\%. Each row is a predicted label,
namely English (correct), the accent's native language, five other
languages, and everything else. Numbers show the percentage for every
cell of 10\% or more; darker cells mean more clips. Most errors go to a
regional language (\texttt{pcm} in West Africa, \texttt{sna} in
Southern Africa, \texttt{swh} in East Africa), not to the accent's
native language. $^\dagger$Fewer than five speakers.}
\label{fig:destinations}
\end{figure}

\begin{table}[t]
\centering
\begin{tabular}{@{}lrr@{}}
\toprule
 & Full & Restricted \\
\midrule
Mean \% labeled as native language & 4.1 & 14.5 \\
\quad same, accents with $\geq$5 speakers only (30 of 39) & 4.9 & 17.3 \\
Accents above 10\% & 7 & 16 \\
Accents above 25\% & 0 & 9 \\
Accents below 1\% & 25 & 5 \\
Pidgin (\texttt{pcm}) & 18.7 & 69.2 \\
Yoruba (\texttt{yor}) & 18.7 & 66.4 \\
Swahili (\texttt{swh}) & 23.1 & 34.6 \\
Luganda (\texttt{lug}) & 9.7 & 33.0 \\
\bottomrule
\end{tabular}
\caption{Headline numbers for the 39 African accents in AfriSpeech-200
(all 54{,}550 clips, English control left out). Every rate is the
average over an accent's speakers. In full decoding the model chooses among all
4{,}017 languages, and in restricted decoding only between English
and the accent's native language. The second row repeats the first
using only the 30 accents with at least five speakers.}
\label{tab:summary}
\end{table}

\textbf{Free decoding rarely names the native language.} When the model
chooses among all 4{,}017 languages, it names the speaker's native
language for 4.1\% of clips in the average accent (Table~\ref{tab:summary}, Figure~\ref{fig:sweep}). Swahili is highest, at
23\%, followed by Pidgin, Afrikaans, and Yoruba at 19\% each. Twenty-two
of the 39 accents (56\%) are at 0\%, seven go above 10\% (Swahili,
Pidgin, Afrikaans, Yoruba, Shona, Xhosa, and Dholuo), and none goes above
25\%.

\textbf{But English is often not recognized as English either.}
Figure~\ref{fig:destinations} shows which label the model gives instead.
Most wrongly labeled clips get not the accent's own native language but a
regional hub language. Nigerian Pidgin (\texttt{pcm}) takes 27--43\% of
the clips for 8 of the 14 other West African accents, Shona (\texttt{sna}) takes up to 39\% for Southern African accents (Sotho, four speakers;
19\% for Zulu, with 52), and Swahili (\texttt{swh}) takes 22--43\% for three other
East African accents, each with fewer than five speakers (12\% for
Luganda, with 22 speakers). Occitan
(\texttt{oci}), a language of southern France that is no accent's native
language here, takes 16--25\% for 12 of the 15 West African accents. For
13 of the 15 West African accents, only 10--26\% of clips are labeled
\texttt{eng} at all, compared with a median of 57\% for East African and
62\% for Southern African accents. Idoma and Ibibio, for example, are
almost never labeled with their own language, but most of their clips
still go to \texttt{pcm} or \texttt{oci} rather than \texttt{eng}.

\textbf{Restricted decoding as a probe.} The restricted setup asks a
narrower question, namely, given only English and the accent's native language,
which does the model score higher? It probes the model's preference
between these two languages; it is not a deployment setting, and a
system that supports both languages would fall between the two
setups. Under this probe the native language wins for 14.5\% of clips in the
average accent. Sixteen accents go above 10\% and nine above 25\%. Pidgin
rises from 19\% to 69\%, Yoruba from 19\% to 66\%, Igbo from 8\% to
57\%, Hausa from 10\% to 35\%, Swahili from 23\% to 35\%, and Luganda
from 10\% to 33\%. The
largest rates rest on many speakers, including Yoruba (683 speakers, 95\% CI
64--69\%), Igbo (374 speakers, 54--60\%), Hausa (248 speakers,
31--39\%), and Swahili (119 speakers, 29--40\%). Keeping only the 30
accents with at least five speakers raises the mean to 17.3\%
(Table~\ref{tab:summary}). Five accents (Ateso,
Chichewa, Ibibio, Idoma, Meru) stay below 1\% in both setups, three of
them with only one or two speakers.

\begin{figure}[t]
\centering
\includegraphics[width=\textwidth]{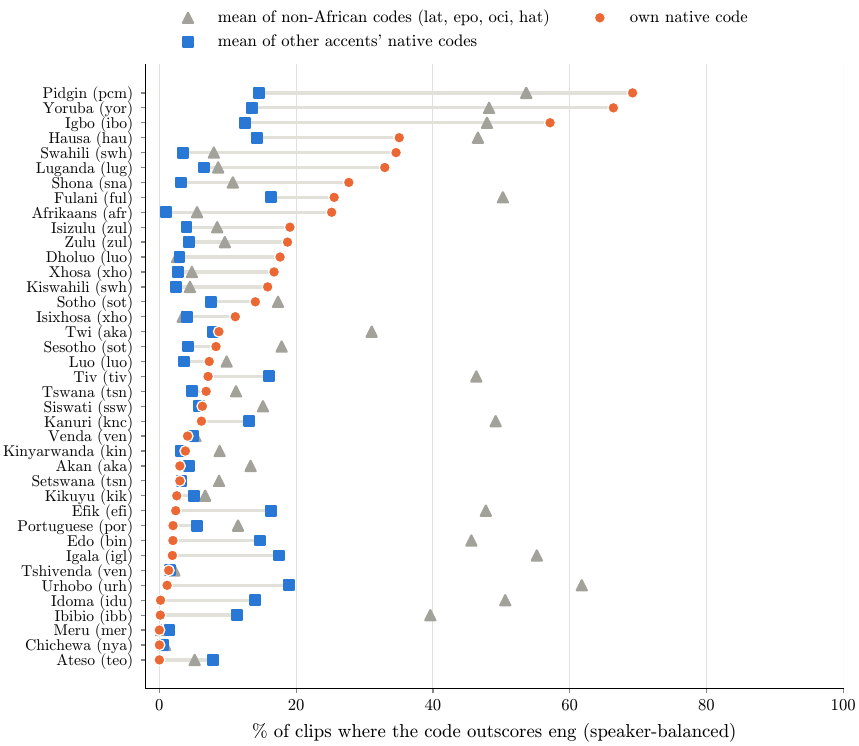}
\caption{Is the pull specific to the accent's own native language? For
each accent (with its native-language code), the share of clips in which
a code scores higher than English, for the accent's own native code (orange
circles), the average of the other accents' native codes (blue squares),
and the average of four non-African codes, Latin, Esperanto, Occitan and
Haitian Creole (grey triangles). All three use the same clips. Rates are
averaged over speakers.}
\label{fig:control}
\end{figure}

\begin{figure}[t]
\centering
\includegraphics[width=\textwidth]{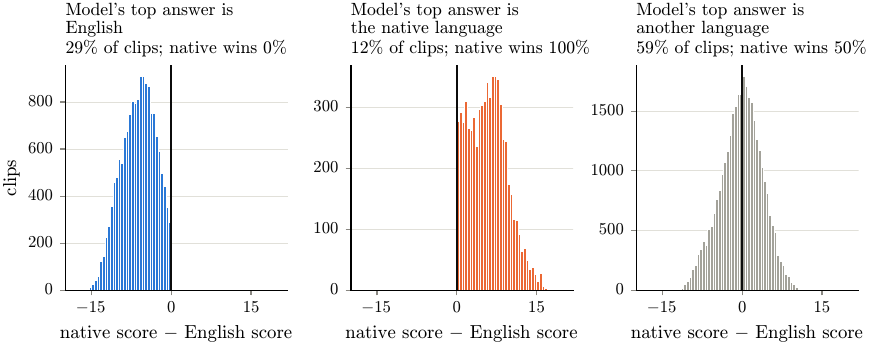}
\caption{How close the restricted decisions are. Each panel shows the
difference between the native-language and English scores (logits),
for clips grouped by the model's top answer among all 4{,}017
languages, which is English, the native language, or another language. Positive
values mean the native language wins the restricted choice. Most clips
(59\%, right panel) are not confidently placed in either English or the
native language, since the model's top pick is another language. For these clips English and the native language both score low, and
which of the two wins is evenly split (native wins 50\%), although the
typical gap is still 2.6 logits and only 15.4\% of restricted errors
fall within one logit. These clips produce 71\% of all restricted errors. Much of
the 14.5\% restricted rate therefore comes from clips the model hears as
neither English nor the native language.}
\label{fig:margins}
\end{figure}

\textbf{How specific is the pull?} A high restricted rate can arise
because English scores low for an accent in general, not because of its
native language in particular. We therefore compare, on the same clips,
how often each accent's own native code scores above English with how
often the other accents' native codes and four non-African codes do
(Figure~\ref{fig:control}). In the average accent the own native code wins for 14.5\% of clips, other accents' codes for 7.7\%, and the non-African codes for 22.4\%, led by Occitan, a
frequent West African error label (17.4\% for Latin and Esperanto alone). For 13 accents, all with at least five speakers, the
own code beats English clearly more often than other accents' codes do
(95\% CI of the per-speaker difference above zero), most of all for
Pidgin (+55 points), Yoruba (+53), Igbo (+45), and Swahili (+31). Yet
the own code is the strongest single competitor to English for only four
accents (Swahili, Kiswahili, Shona, and Afrikaans); more often it is
\texttt{sna} (12 accents), \texttt{oci} (10), or \texttt{swh} (6). A second control points
the same way for the Nigerian accents. AfriSpeech-200's English accent
label, whose 11 speakers are all Nigerian and have no L1 label, shows
nearly the same pull toward Nigerian languages, with \texttt{pcm} beating
English for 61\% of its clips (69\% for Pidgin-accented speakers),
\texttt{yor} for 59\% (66\% for Yoruba), \texttt{ibo} for 55\% (57\% for
Igbo), and \texttt{hau} for 28\% (35\% for Hausa). With 11 speakers these
control rates are uncertain (95\% CIs about $\pm$20 points), but they
suggest that for the Nigerian accents the pull is largely regional
rather than tied to each speaker's native language.

\textbf{A native-English baseline.} To see how often African codes beat
English when there is no African accent at all, we scored all
19{,}137 segments of EdAcc \citep{sanabria2023edacc}, English
conversations recorded over video calls, with the same two models. We
kept the 38 speakers whose native language is English and whose variety
is not African (British, Irish, Scottish, American, Jamaican, and Indian
English, and one speaker of Indonesian English) and segments of at least one second. For these speakers
MMS-LID's African native codes beat English for only 3.1\% of segments
on average (95\% CI 1.7--4.8; 6.4\% for ECAPA), against 14.5\% for the
AfriSpeech accents' own codes. Code by code, the AfriSpeech rate lies
above the native-English 95\% interval for 23 of the 31 native codes, widely for \texttt{pcm} (69\% vs.\ 2\%), \texttt{yor} (66\%
vs.\ 10\%), and \texttt{ibo} (57\% vs.\ 5\%), though seven of the 23
are codes the accents rarely trigger (under 6\%). The four non-African codes beat
English for 11.8\% of native-English segments, so part of their high
rate on AfriSpeech reflects English scoring low in general. EdAcc's five
Nigerian English speakers show the Nigerian pull in conversation too
(\texttt{yor} 64\%, \texttt{ibo} 40\%, \texttt{hau} 40\%). The low
baseline does not mean the task is easy, because MMS-LID labels only
52\% of these segments as English.

\textbf{How close are the restricted decisions?} Figure~\ref{fig:margins}
splits clips by the model's free-decoding answer. When that answer is
English (28.7\% of clips) or the native language (12.1\%), the restricted
decision is not close, and the median gap between the two scores is about 6
logits. For the remaining 59.2\% of clips the free answer is a third
language. For these clips the native language wins the restricted choice
half of the time (49.8\%), and the scores are closer (median gap 2.6
logits). They produce 70.9\% of all restricted errors, but only 15.4\% of
restricted errors are near-ties with a gap below one logit. Excluding all third-language clips whose two scores are within one
logit, whichever language wins, lowers the mean restricted rate only
from 14.5\% to 13.5\% (eight instead of nine accents above 25\%). Much of the
restricted rate therefore comes from clips the model does not
confidently place in either language, rather than from coin flips.

\textbf{Pidgin reflects accent, not creole.} Nigerian Pidgin
(\texttt{pcm}) is an English-lexified creole, so a \texttt{pcm} label
could be correct for creole speech. AfriSpeech-200 speakers, however,
read prompts. None of the 439 Pidgin prompt transcripts available to us
(the training split) contains any of 23 common Nigerian Pidgin function
words or phrases (e.g.\ \textit{dey}, \textit{wetin}, \textit{una},
\textit{abeg}); they are standard English clinical and general
sentences. On these clips the model still prefers \texttt{pcm} to
English for 64\% (clinical prompts) and 86\% (general prompts) of clips,
averaged over speakers. The Pidgin result reflects how the speakers
sound, not what they say. Local words in the prompts do not explain the
other Nigerian accents either. About 23\% of Yoruba and Igbo prompts
contain a Nigerian name or place (e.g.\ Oyo, Kaduna) or another
capitalized word that is not English. Within speakers, these clips are
labeled native somewhat more often (Yoruba 75\% vs.\ 65\%), but on
prompts without such words the restricted rate stays at 65\% for Yoruba,
58\% for Igbo, and 36\% for Hausa, close to their rates over all clips.

\begin{table}[t]
\centering
\small
\begin{tabular}{@{}lrrrrrr@{}}
\toprule
 & & \multicolumn{3}{c}{Restricted (\%)} & \multicolumn{2}{c}{Own $-$ region (points)} \\
\cmidrule(lr){3-5}\cmidrule(l){6-7}
Accent & Spk. & MMS & ECAPA & ECAPA $-$ MMS & MMS & ECAPA \\
\midrule
Kiswahili  & 5 & 8  & 94 & $+86^*$ & $-22^*$ & $+3$ \\
Swahili    & 5 & 52 & 92 & $+40^*$ & $+22^*$ & $+1$ \\
Hausa      & 5 & 36 & 56 & $+20^*$ & $+14$   & $+4$ \\
Yoruba     & 5 & 76 & 82 & $+6$    & $+24^*$ & $+24^*$ \\
Afrikaans  & 5 & 26 & 32 & $+6$    & $+24^*$ & $+28^*$ \\
Shona$^\dagger$      & 3 & 43 & 23 & $-20$ & $+3$ & $-7$ \\
Portuguese$^\dagger$ & 1 & 0  & 10 & $+10$ & -- & -- \\
\midrule
Mean (7)   &   & 34.5 & 55.6 & & & \\
\bottomrule
\end{tabular}
\caption{MMS-LID and ECAPA-TDNN (VoxLingua107) on the same sample (up to five speakers with at least ten clips each,
ten clips per speaker), for the seven accents whose
native language both models cover. Restricted is the share of clips in which
the native language scores higher than English, averaged over speakers.
Own $-$ region is how many points more often the native code beats English
for the accent's own speakers than for the other accents of the same
region (Swahili and Kiswahili are not counted as each other's
neighbours). $^*$The 95\% interval from resampling speakers excludes zero.
$^\dagger$Fewer than five speakers.}
\label{tab:ecapa}
\end{table}

\textbf{A second model shows the same pattern.} To check whether these
errors are specific to MMS-LID, we ran an independently trained LID
model, the SpeechBrain language-identification model, which uses the
ECAPA-TDNN architecture \citep{desplanques2020ecapa} and is trained on
VoxLingua107 \citep{valk2021voxlingua107} (107 languages), on a fixed
sample of the same data, with ten clips each from up to five speakers per accent who have at least
ten clips, chosen by a deterministic hash (1{,}550 clips, 155
speakers, 39 accents). MMS-LID was scored again on the same clips; its
mean restricted rate on this sample is 16.3\%, close to the 14.5\% on
all clips. ECAPA recognizes English even less often than MMS-LID, as on
average it labels 13\% of clips as English (41\% for MMS-LID), lower for
37 of the 39 accents, and its most frequent labels are Swahili
(\texttt{sw}, 18\% of clips), Latin (16\%), Yoruba, and Hausa.
VoxLingua107 contains the native languages of only seven of the
accents, so the restricted probe can be compared directly only for these
(Table~\ref{tab:ecapa}). For them, ECAPA prefers the native language to
English more often than MMS-LID does (mean 55.6\% vs.\ 34.5\%), clearly
so for Kiswahili, Swahili, and Hausa. The regional hub pattern is
stronger still, as \texttt{sw} scores above English for 92\% of East
African clips, 61\% of West African, and 45\% of Southern African. As
with MMS-LID, much of the pull is regional rather than tied to each
speaker's own language, since ECAPA's \texttt{sw} beats English about as often
for the other East African accents as for Swahili and Kiswahili. Yoruba
and Afrikaans stand out in both models, as their own code beats English
24--28 points more often for their own speakers than for the other
accents of their region, although ECAPA's intervals only just exclude zero. With
five speakers per accent these comparisons are coarse, but they show
that the confusion is not a quirk of one model.

\section{Limitations}
\label{sec:limitations}

This sweep reports indirect evidence from the model's output, and no
wrong label has been checked by ear, so high rates fit the
accent-confusion pattern without proving it. The accent-to-code mapping
was built by hand and checked against the model's label list, which
catches codes that do not exist but not codes that mean a different
language than intended. Nine accents have fewer than five speakers in
the whole of AfriSpeech-200, so their rates describe very few people. Two of the seven accents
above 10\% under free decoding rest on one speaker, Dholuo, which has a
single speaker, and Xhosa, where one speaker with a single clip raises
the rate from 2.7\% to 10.8\%.
A small number of
audio files (76, covering 0.3\% of clips) appear twice in AfriSpeech-200 under
different speaker IDs, 62 of them under two different accent labels.
This is too few to change our results. The restricted two-way setup is simpler than a real system, which
usually chooses among more than two languages, and we chose it on
purpose to isolate the accent-versus-English question, not to copy a
real deployment. Finally, only \texttt{facebook/mms-lid-4017}
was run on every clip. The second model, ECAPA-TDNN, was run on a sample of 1{,}550 clips (at most five speakers per accent,
each with at least ten clips), and its label set
covers the native languages of only seven of the 39 accents, so its
per-accent comparisons have wide intervals. Other large multilingual LID
models are not tested here. The native-English baseline comes from a
different corpus (conversations over video calls, 38 speakers), so it is
compared with AfriSpeech-200 code by code rather than on the same
speakers or recordings.

\ifarxiv\else
\par\vspace{4pt}
\noindent\begin{minipage}{\textwidth}
\makeatletter\def\@captype{table}\makeatother
\centering
\scriptsize
\setlength{\tabcolsep}{4pt}\renewcommand{\arraystretch}{0.85}
\begin{tabular}{@{}ll@{\hspace{10pt}}ll@{\hspace{10pt}}ll@{\hspace{10pt}}ll@{\hspace{10pt}}ll@{}}
\toprule
Accent & Code & Accent & Code & Accent & Code & Accent & Code & Accent & Code \\
\midrule
Afrikaans & \texttt{afr} & Hausa & \texttt{hau} & Kikuyu & \texttt{kik} & Sesotho & \texttt{sot} & Tswana & \texttt{tsn} \\
Akan & \texttt{aka} & Ibibio & \texttt{ibb} & Kinyarwanda & \texttt{kin} & Setswana & \texttt{tsn} & Twi & \texttt{aka} \\
Ateso & \texttt{teo} & Idoma & \texttt{idu} & Kiswahili & \texttt{swh} & Shona & \texttt{sna} & Urhobo & \texttt{urh} \\
Chichewa & \texttt{nya} & Igala & \texttt{igl} & Luganda & \texttt{lug} & Siswati & \texttt{ssw} & Venda & \texttt{ven} \\
Dholuo & \texttt{luo} & Igbo & \texttt{ibo} & Luo & \texttt{luo} & Sotho & \texttt{sot} & Xhosa & \texttt{xho} \\
Edo & \texttt{bin} & Isixhosa & \texttt{xho} & Meru & \texttt{mer} & Swahili & \texttt{swh} & Yoruba & \texttt{yor} \\
Efik & \texttt{efi} & Isizulu & \texttt{zul} & Pidgin & \texttt{pcm} & Tiv & \texttt{tiv} & Zulu & \texttt{zul} \\
Fulani & \texttt{ful} & Kanuri & \texttt{knc} & Portuguese & \texttt{por} & Tshivenda & \texttt{ven} & & \\
\bottomrule
\end{tabular}
\caption{Accent-to-language mapping, the MMS-LID-4017 code used as the native language of each of the 39 accents.}
\label{tab:codes}
\end{minipage}
\fi

\ifarxiv
\newpage
\appendix
\section{Accent-to-language mapping and per-accent results}
\label{app:mapping}

Table~\ref{tab:mapping} lists every accent we evaluate, the MMS-LID-4017
code we use as its native language, and its results. ``Source'' is
\emph{main} for the run reported in the submitted version and
\emph{added} for the four accents scored after submission with
corrected codes.
Rates are averaged over speakers; intervals resample speakers.
$^\dagger$Fewer than five speakers.

\begin{table}[!ht]
\centering
\footnotesize
\begin{tabular}{@{}llllrrrr@{}}
\toprule
Accent & Code & Region & Source & Speakers & Clips & Full \% & Restricted \% (95\% CI) \\
\midrule
Pidgin & \texttt{pcm} & West & main & 20 & 510 & 18.7 & 69.2 (57--80) \\
Yoruba & \texttt{yor} & West & main & 683 & 15{,}378 & 18.7 & 66.4 (64--69) \\
Igbo & \texttt{ibo} & West & main & 374 & 8{,}654 & 7.7 & 57.1 (54--60) \\
Hausa & \texttt{hau} & West & main & 248 & 5{,}749 & 9.8 & 35.1 (31--39) \\
Fulani & \texttt{ful} & West & main & 18 & 311 & 0.6 & 25.6 (14--39) \\
Twi & \texttt{aka} & West & added & 22 & 1{,}559 & 0.0 & 8.7 (3--16) \\
Tiv & \texttt{tiv} & West & main & 14 & 120 & 0.0 & 7.1 (1--16) \\
Kanuri & \texttt{knc} & West & added & 7 & 86 & 0.0 & 6.1 (1--13) \\
Akan & \texttt{aka} & West & main & 6 & 157 & 0.0 & 3.0 (0--9) \\
Efik & \texttt{efi} & West & main & 11 & 269 & 0.0 & 2.4 (1--4) \\
Edo & \texttt{bin} & West & main & 12 & 237 & 0.0 & 2.0 (0--5) \\
Igala & \texttt{igl} & West & main & 31 & 910 & 0.0 & 1.9 (1--3) \\
Urhobo & \texttt{urh} & West & main & 32 & 642 & 0.0 & 1.1 (0--2) \\
Idoma & \texttt{idu} & West & main & 72 & 1{,}870 & 0.0 & 0.2 (0--0) \\
Ibibio & \texttt{ibb} & West & main & 39 & 565 & 0.0 & 0.1 (0--0) \\
Swahili & \texttt{swh} & East & added & 119 & 6{,}314 & 23.1 & 34.6 (29--40) \\
Luganda & \texttt{lug} & East & main & 22 & 722 & 9.7 & 33.0 (19--48) \\
Dholuo$^\dagger$ & \texttt{luo} & East & main & 1 & 68 & 10.3 & 17.6 (--) \\
Kiswahili & \texttt{swh} & East & added & 6 & 824 & 9.0 & 15.8 (9--24) \\
Luo$^\dagger$ & \texttt{luo} & East & main & 4 & 233 & 2.9 & 7.3 (1--13) \\
Kinyarwanda & \texttt{kin} & East & main & 9 & 467 & 0.5 & 3.8 (0--9) \\
Kikuyu$^\dagger$ & \texttt{kik} & East & main & 4 & 229 & 0.0 & 2.5 (0--6) \\
Ateso$^\dagger$ & \texttt{teo} & East & main & 1 & 63 & 0.0 & 0.0 (--) \\
Meru$^\dagger$ & \texttt{mer} & East & main & 2 & 58 & 0.0 & 0.0 (0--0) \\
Shona & \texttt{sna} & Southern & main & 8 & 138 & 14.9 & 27.7 (8--48) \\
Afrikaans & \texttt{afr} & Southern & main & 33 & 2{,}047 & 18.7 & 25.2 (16--35) \\
Isizulu & \texttt{zul} & Southern & main & 48 & 1{,}044 & 1.8 & 19.1 (11--27) \\
Zulu & \texttt{zul} & Southern & main & 52 & 1{,}791 & 3.0 & 18.7 (12--27) \\
Xhosa & \texttt{xho} & Southern & main & 12 & 389 & 10.8 & 16.8 (1--36) \\
Sotho$^\dagger$ & \texttt{sot} & Southern & main & 4 & 182 & 0.0 & 14.0 (1--35) \\
Isixhosa & \texttt{xho} & Southern & main & 9 & 209 & 1.0 & 11.1 (3--23) \\
Sesotho & \texttt{sot} & Southern & main & 10 & 131 & 0.0 & 8.3 (3--14) \\
Tswana & \texttt{tsn} & Southern & main & 18 & 385 & 0.0 & 6.8 (2--13) \\
Siswati & \texttt{ssw} & Southern & main & 5 & 96 & 0.0 & 6.3 (0--17) \\
Venda$^\dagger$ & \texttt{ven} & Southern & main & 2 & 98 & 0.0 & 4.1 (0--8) \\
Setswana & \texttt{tsn} & Southern & main & 39 & 1{,}585 & 0.0 & 3.0 (1--5) \\
Portuguese$^\dagger$ & \texttt{por} & Southern & main & 1 & 50 & 0.0 & 2.0 (--) \\
Tshivenda & \texttt{ven} & Southern & main & 5 & 351 & 0.0 & 1.4 (0--3) \\
Chichewa$^\dagger$ & \texttt{nya} & Southern & main & 1 & 59 & 0.0 & 0.0 (--) \\
\bottomrule
\end{tabular}

\caption{All 39 accents, grouped by region and sorted by the restricted rate.}
\label{tab:mapping}
\end{table}
\fi

\ifarxiv\else\clearpage\fi
\vskip 0.2in
\bibliography{main}

\end{document}